\documentclass[conference]{IEEEtran}
\usepackage{times}

\let\labelindent\relax
\usepackage[numbers]{natbib}
\usepackage{multicol}
\usepackage[bookmarks=true]{hyperref}
\usepackage{graphicx}
\usepackage{booktabs}
\usepackage{multirow}
\usepackage{makecell}
\usepackage{amsmath}
\usepackage{enumitem}
\usepackage{xcolor}
\usepackage{comment}

\begin{document}

\title{An Agentic Meta-Prompting Approach for Robots to Infer Human Perceptions of Their Behavior}

\author{
\authorblockN{
Qiping Zhang\textsuperscript{1},
Kate Choi\textsuperscript{1},
Austin Narcomey\textsuperscript{1},
Hao-Tien Lewis Chiang\textsuperscript{2},
Marynel V\'azquez\textsuperscript{1}
}
\authorblockA{
\textsuperscript{1}Yale University,
\textsuperscript{2}Google DeepMind
}
}

\maketitle

\begin{abstract}
A robot's success in social environments often depends on how people perceive its behavior. Large models can infer these perceptions from interaction data, but their performance depends on the prompt, which researchers often design for a given interaction through slow, trial and error. To facilitate this, we investigate agentic meta-prompting for this problem considering data protection constraints typical of Human-Robot Interaction (HRI). A builder agent retrieves relevant knowledge from the web and iteratively refines a prompt function, while a predictor applies it to sensitive interaction data without Internet access. Across 10 HRI datasets spanning 20 types of human perceptions, we find evidence that our approach with Gemini 3.8 Flash and DeepSeek V4.1 Flash often outperforms (or matches) expert-written prompts and tends to improve over 3 refinement iterations. For the hardest datasets, we find that more iterations with Gemini 3.8 Flash do not help, but making the distribution of training examples more balanced can be beneficial. We discuss ways forward for more scalable modeling of human perceptions.
\end{abstract}

\IEEEpeerreviewmaketitle

\section{Introduction}

A robot's success in social environments often depends on how people perceive its behavior, e.g., is it competent~\cite{zhang2025predicting}, socially appropriate~\cite{shrec-LeeD-RSS-26,candon_react} or enjoyable~\cite{Irfan_2026}? The ability to infer these perceptions, often referred to as meta-perception in psychology and cognitive science~\cite{carlson2016metaperceptions}, is critical for robots to improve their behavior in social environments~\cite{zhou2018cost}.

Building a predictive model of human perceptions, however, requires substantial effort. Even when ground-truth human perceptions are already measured via surveys administered during user studies, training effective machine learning models from scratch remains difficult. One reason is that datasets for this task are small, e.g., because surveying users about their perceptions is slow and costly for an interaction~\cite{zhang2023self}.

Large language models (LLMs) offer an alternative approach to predicting human perceptions of robots. By encoding broad knowledge about people and social situations, LLMs can predict human judgments from a prompt with few~\cite{shrec-LeeD-RSS-26} or no labeled examples~\cite{zhang2023llm_human_models}. This shifts the development effort from training a model to engineering a prompt~\cite{zhang2025few}. Prompt engineering, however, is itself a brittle craft: performance depends on how the task and the observations of the interaction---the features for the prediction task---are described. Finding a good prompt often requires domain expertise and trial and error. 

Recent AI research suggests that the search for a good prompt is itself a task that an LLM agent, a model that calls tools and acts on their results over many steps, can carry out~\cite{li2025survey}. Agents have been found to be effective at solving tasks that have a clear measure of success ~\cite{wang2024promptagent,lange2026shinkaevolve}, and a dataset of human perceptions, however small, provides one.

We therefore propose \emph{agentic meta-prompting} for building predictive models of human perceptions of robots in Human-Robot Interaction (HRI). Instead of a domain expert writing the prompt, an LLM agent, the \emph{builder}, first researches the task. Then, the builder agent generates a \emph{prompt function} that turns each observation of an interaction into a task prompt for a downstream \emph{predictor} model. Finally, the builder refines the function iteratively based on performance feedback.

We evaluated agentic meta-prompting on ten HRI datasets that span a broad range of interactions and perceptions, from whether a person enjoyed a conversation with a robot to how fair a robot was as a game partner. Gemini 3.8 Flash served as our main builder, and we repeated the core experiments with an open-weight model, DeepSeek V4.1 Flash. Every prompt was scored on participants held out from its construction. Four research questions (RQs) organized the evaluation: how well agent-built prompts perform compared with expert-written prompts (\emph{RQ1}); whether the predictor should itself be an agent that reasons over several steps and can run code on an observation (\emph{RQ2}); whether adding video frames to the observations improves prediction performance (\emph{RQ3}); and how the build process can be changed to close the gap where our approach falls furthest behind expert prompts (\emph{RQ4}).

In summary, this paper has three main contributions. First, we introduce agentic meta-prompting for inferring human perceptions of robots in HRI, within an architecture that lets the builder agent use the Internet while keeping the interaction data out of its reach. Second, we provide a systematic evaluation spanning ten HRI datasets. Third, we analyze what makes agent-built prompts work, where they fail, and which changes to the build process help address those failures.

\section{Related Work}

\noindent\textbf{Predicting Human Perceptions of Robots.}
%
Recent work uses LLMs to predict human perceptions of robots~\cite{zhang2023llm_human_models,wachowiak2024aligned,claure2025inferring}. LLMs facilitate making these predictions with much fewer training examples than a model trained from scratch would typically require~\cite{zhang2025predicting,shrec-LeeD-RSS-26}, and few-shot inferences can be personalized to boost performance~\cite{zhang2025few}. Although results are not perfect, zero-shot LLM predictions are also very appealing~\cite{shrec-LeeD-RSS-26,claure2025inferring,zhang2023llm_human_models} as HRI data collection is slow and expensive.

HRI data often comes with restrictions on how it can be stored and shared~\cite{rueben2018privacy}, a concern that is particularly salient for LLMs~\cite{bagdasarian2024airgapagent}. Thus, we study meta-prompting with data protection considerations in this work.

\vspace{0.5em}
\noindent\textbf{Prompt Optimization.} 
Prompt engineering is often regarded as an art as much as a science~\cite{wachowiak2024aligned}. To cut down on manual iteration, automated prompt engineering techniques have emerged~\cite{li2025survey}. This includes meta-prompting that leverages LLMs themselves to design more effective prompts either zero-shot or with training examples~\cite{yang2024opro}, as well as non-LLM gradient-based or search-based optimization techniques~\cite{deng2022rlprompt}. 

Our work is inspired by PACE~\cite{dong2024pace}, an actor-critic approach that iteratively refines an LLM prompt. Like their actor, our predictor executes the most recent prompt, which our builder writes as their critic does. But our builder is an agent with tools (e.g., Internet search), not a single LLM call. Further, our predictor has restricted connectivity for data protection.

\section{Problem Setup}
The goal is to infer, based on observations of a human--robot interaction, how people (a user or third-party observers, depending on the dataset) perceived the robot. To study this prediction problem, we use existing datasets that provide recordings of human-robot interactions from user studies together with human perceptions of the robot. These perceptions are collected with surveys that measure, for example, the robot's competence~\cite{zhang2025predicting} or social appropriateness~\cite{shrec-LeeD-RSS-26,candon_react}. 

We refer to one interaction paired with a perception dimension as a \emph{prediction task} $\tau$, with examples $(\mathbf{x}, y)$. The observation $\mathbf{x}$ is a window of the interaction preceding the perception report, and may combine multimodal time series (e.g., body pose, gaze, facial affect, prosody), video frames, and transcripts. The label $y$ is the binary or ordinal (Likert) rating collected in relation to the robot at the end of the window. The ratings are provided from the robot users themselves or third-party annotators. When the ratings are obtained from multiple third-party annotators who review the same interaction window $\mathbf{x}$, we set the example’s label $y$ to the median human rating.

For each prediction task, the data is split by HRI study session into a \emph{seen} set $S$, available during development, and an \emph{unseen} set $U$, held out to test generalization to new interactions. Each task also has a specification $\Phi$ in natural language that describes it without revealing any example. This includes  a description of the interaction scenario, a definition of the relevant human perception and its rating scale, and an observation schema that lists each available feature with its meaning, structure, and summary statistics over the set $S$.

\begin{figure}[t]
    \centering
    \includegraphics[width=.9\linewidth]{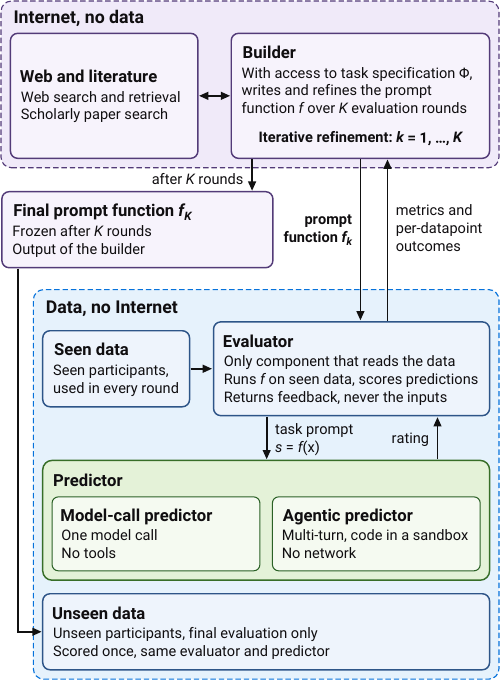}
    \caption{
        Overview of the proposed agentic meta-prompting approach. 
    }
    \label{fig:system}
\end{figure}

\section{Method: Agentic Meta-Prompting for Inferring Human Perceptions of Robots}

We predict labels $y$ with a pretrained large multimodal model $M$, which may operate as a single model-call predictor or a sandboxed agentic predictor. Specifically, the \emph{predictor} $M$ computes $\hat{y} = M\bigl(f(\mathbf{x}); \sigma)$, where $\sigma$ is a fixed system prompt and the \emph{prompt function} $f$ returns a task prompt, $s=f(\mathbf{x})$, that states the task and presents relevant aspects of the observation $\mathbf{x}$. With $M$ and $\sigma$ fixed, the problem is to construct a suitable function $f$ to generate effective prompts for the predictor. 

Fig.~\ref{fig:system} shows an overview of our approach. We generate prompt functions $f$ using an AI agent, the \emph{builder}, that can request information about $\Phi$ and acquire domain knowledge from the web and scientific literature via tool calling. The builder gets feedback from an \emph{evaluator} module, which executes a candidate prompt function with the predictor $M$ on the seen data $S$. The evaluator returns performance feedback that the builder uses to improve $f$ over multiple rounds.

One could imagine optimizing the prompt function by providing the builder the examples from the seen data $S$ directly, skipping the separate predictor. But HRI datasets often come with data-sharing limitations that make it risky for the builder, which has Internet access, to directly access the observations. Thus, we separate builder and predictor: the builder can use the Internet to gather domain knowledge but never sees the raw data; the predictor sees the data in an isolated, controlled environment. Our approach is tested on an enterprise cloud provider (Google Cloud), although local LLMs could be used instead in the future.

\subsection{Builder: Knowledge-Grounded Prompt Construction}
The builder receives a single instruction that is identical across tasks. It states the goal, the interface the prompt function must implement, the predictor's system prompt $\sigma$, the constraints on $f$, and a budget of rounds to improve the function and time. The builder's instruction prescribes no workflow, features or prompting strategy.

Writing a function rather than a single prompt lets the builder decide how each observation is presented---which modalities, features, time steps, and video frames to show---and how to lay them out without ever inspecting real inputs $\mathbf{x}$. The final prompt function output by the builder is a reusable, inspectable artifact that can be applied to new examples from the same type of interaction beyond those in the seen set $S$.

\textbf{Sources of knowledge.} Via tool calling, the builder can draw from (i) the specification $\Phi$, with a few illustrative prompt functions applied to synthetic observations that convey the input and output format; (ii) web search, page retrieval, and a scholarly search engine, used to ground the prompt in prior findings on the perception, its behavioral correlates, and the interaction setting; and (iii) performance feedback from the evaluator (Sec.~\ref{sec:evaluator}). The scenario description does not reveal the name of the dataset or paper it came from.

\textbf{Constraints on the prompt function.} First, $f$ may select but not transform features: it may choose which features, time steps, and frames to present, but may not alter observed values or compute new ones. All inference over the observations is thereby left to the predictor. Second, $f$ must instruct the predictor to answer with a rating and a short explanation for the prediction made. The rating is scored, and the few concise sentences for the explanation are returned to the builder.\footnote{Across all of our experiments, we did not find evidence that the predictor leaked raw example data to the builder via the short explanation. For example, an explanation looked like: “The dialogue across the multi-turn window exhibits smooth, coherent, and highly grounded turn-taking. The robot actively listens, accurately reflects on the participant’s reflections, and asks relevant, thoughtful follow-up questions without interruptions, dead air, or latency issues across the $\sim$108-second window.”}

\subsection{Predictor: Model-Call and Agentic}
Given the system prompt $\sigma$, the predictor turns the task prompt $s = f(\mathbf{x})$ into a rating. We consider two predictors: 1) the \emph{model-call} predictor answers in a single call to the large model and has no tool access; and 2) the \emph{agentic} predictor may reason over multiple turns, open the selected video frames, and run Python code via Bash, with access to the Python standard library as well as 
NumPy, SciPy, pandas, scikit-learn, Pillow, OpenCV, and Matplotlib. The agentic predictor runs inside an isolated sandbox with no Internet access. 

\subsection{Iterative Prompt Function Refinement and Final Evaluation}
\label{sec:evaluator}
Without loss of generality, consider round $k \in \{1, \dots, K\}$ in the prompt improvement process. The builder writes a prompt function $f_k$ potentially considering $\Phi$,  external knowledge it has gathered, and earlier prompt functions and their feedback. The evaluator then runs it on the seen data and provides feedback.
%
The  feedback is designed to be informative about the predictor's behavior without exposing the data. It reports performance metrics on the seen data and, for every scored observation, the predicted rating, the predictor's explanation, the true rating, and whether the prediction was correct---never the observation itself. The builder can thus diagnose why a prompt fails, e.g., because the predictor collapses onto one class or misinterprets a feature.

When the builder starts a task, its system prompt specifies the round budget $K$ and the time budget. When its budget is spent, or earlier if the builder decides to stop, it returns the last prompt function it estimated. 

\section{Experimental Setup}

\textbf{Datasets and tasks.} We evaluate on ten HRI datasets: HRI CUES \cite{Irfan_2026}, PIE \cite{candon_pie}, REACT-NAO \cite{candon_react}, REACT-Shutter \cite{candon_react}, Robot Errors in Data-driven HRI \cite{ravishankar_robot_errors}, SEAN TOGETHER \cite{zhang2025few}, SHREC Empathic \cite{shrec-LeeD-RSS-26, shen-etal-2024-empathicstories}, SHREC Wellness Dorm \cite{shrec-LeeD-RSS-26, jeong_wellness_dorm}, SHREC Wellness Home \cite{shrec-LeeD-RSS-26, jeong_wellness_home} and Space Invaders Fairness \cite{claure2025inferring}. Pairing each dataset with every perception dimension it measures gives 34 prediction tasks, 29 with binary labels and 5 with ordinal ratings on a 3-, 5- or 7-point scale. Each task is split by study sessions into a seen set (51 to 1,641 datapoints) and an unseen set (108 to 1,474). In 26 tasks from six datasets, the observations include video frames. We evaluate approaches on these tasks with and without images; the other 8 tasks have tabular features only. 

\textbf{Research questions (RQs).} First, RQ1 asks: How does meta-prompting with a model-call predictor compare against prompts created by the authors of a given dataset on tasks without images? Second, RQ2 asks: Is there an advantage for the agentic predictor vs. the model-call predictor? Third, RQ3 investigates whether image features facilitate inference. Finally, we conduct exploratory analyses to understand how performance could be improved in challenging tasks (RQ4).

\textbf{Models and baselines.} Our main builder is Gemini 3.8 Flash. We repeat the 34 tasks without images with DeepSeek V4.1 Flash to confirm our findings are not tied to a single model. For simplicity, the predictor always runs on the same model as the builder. The builder uses a LangChain Deep Agents harness with web search, page retrieval, and scholarly search through Ai2 Asta~\cite{bragg2026astabench}, and has $K = 3$ rounds (unless specified otherwise). For 30 tasks (all datasets but REACT-NAO and REACT-Shutter), the dataset's authors had provided an expert prompt that we adopt as a baseline. 
Specifically, we compare our approach against the expert prompt 
on the unseen set using the same predictor model, both in its zero-shot form and in a few-shot form with one labeled example per target class 
drawn from the seen set.


\textbf{Evaluation.} For each method, task, and model under consideration, we compute results 10 times on the unseen set $U$ with the same evaluator used for prompt improvement. 
We report F1 score for the tasks, while the appendix will report both F1 and mean absolute error (MAE) for every task. 

Given a task and model, we compare two methods with a Bayesian t-test over the 10 repetitions~\cite{benavoli2017time}, 
and estimate effects averaged over tasks with a hierarchical model~\cite{corani2017statistical}. The test uses a region of practical equivalence (ROPE) of $\pm 0.01$ F1~\cite{kruschke2018rejecting, corani2017statistical} and requires a posterior probability of at least 0.95~\cite{benavoli2017time}. For reporting, we apply the following rules in order to make conclusions by task: a difference is \emph{credible} when it lies beyond the ROPE in one direction; two methods are \emph{practically equivalent} when their difference lies within the ROPE; one method \emph{matches or outperforms} another when its performance minus that of the other lies above $-0.01$; otherwise, the result is \emph{undecided} (also stated as \emph{inconclusive}).


\begin{figure}[tp]
    \centering
    \includegraphics[width=.94\linewidth]{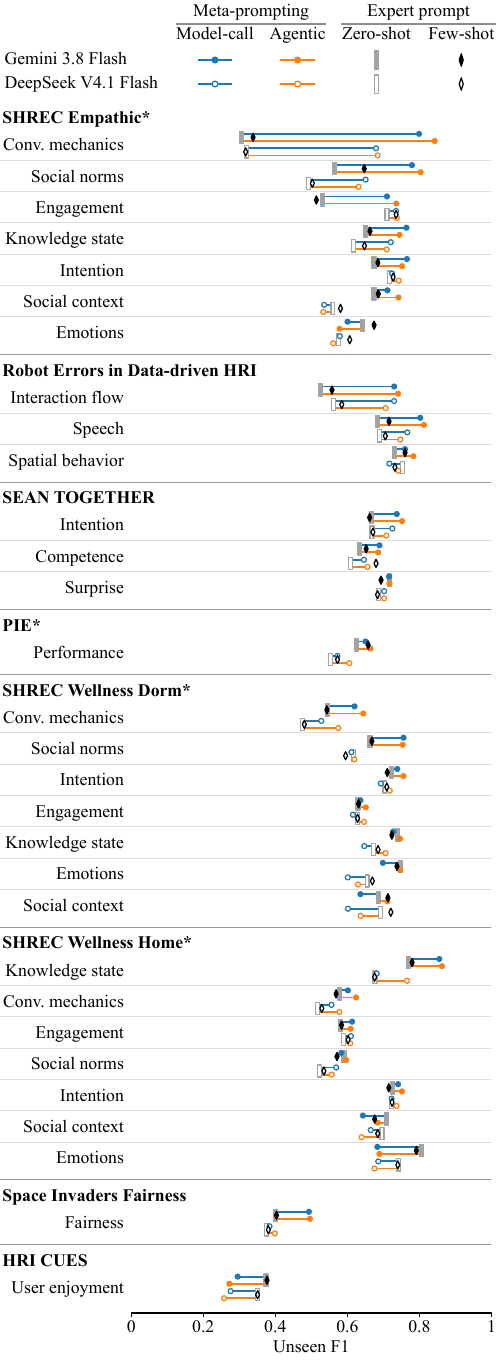}
    \vspace{-1em}
    \caption{Mean F1 over 10 repetitions on unseen data. Image features are not considered.  Lines from zero-shot to meta-prompting results convey improvement or the lack thereof. * means a request for data access is needed.}
    \label{fig:expert_compare}
\end{figure}

\section{Results}


\subsection{RQ1: Meta-Prompting (Model Call) vs.\ Human Prompts}
\label{sec:rq1}

Fig.~\ref{fig:expert_compare} shows the results for meta-prompting with the model-call predictor (blue markers) on the 30 tasks that have expert prompts written by dataset authors. When meta-prompting used Gemini 3.8 Flash, it credibly outperformed zero-shot prompts by humans with the same model in 15 tasks, matched or outperformed them in 6 more, and was found to be credibly worse in 5. The Bayesian analyses led to undecided results in 4 tasks. Using DeepSeek V4.1 Flash, meta-prompting credibly outperformed the zero-shot expert prompts in 10 tasks, matched or outperformed them in 2 more, and was credibly worse in 5. Inconclusive results were found for 13 tasks. The few-shot form of the expert prompts often performed similarly to the zero-shot form. With Gemini, meta-prompting credibly outperformed few-shot prompts in 13 tasks, matched or outperformed them in 6 more, and was credibly worse in 5. Undecided results were found for 6 tasks. With DeepSeek, meta-prompting credibly outperformed few-shot prompts in 9 tasks, matched or outperformed them in 1 more, was credibly worse in 5.  Plus, 15 tasks had undecided results. We attribute more undecided results with DeepSeek to more prediction variability across repetitions. 
Overall, the results suggest that meta-prompting can facilitate inferring human perceptions.

\subsection{RQ2: Agentic vs.\ Model-Call Predictor}
\label{sec:rq2}
We considered all 34 tasks, even those without an expert prompt, to compare predictors for meta-prompting. 
Differences between the agentic and model-call predictors on unseen data were small ($-0.03$ to $+0.08$ F1). 
When meta-prompting used Gemini 3.8 Flash, the agentic predictor credibly outperformed the model-call predictor in 2 tasks, matched or outperformed it in 10 more, and was undecided in 22. Using DeepSeek V4.1 Flash, the agentic predictor credibly outperformed the model-call predictor in 2 tasks, matched or outperformed it in 9 more, and was undecided in 23.

\begin{figure}[t]
    \centering
    \includegraphics[width=.7\linewidth]{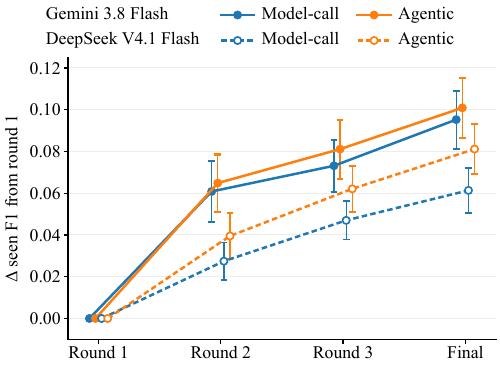}
    \caption{
        Change in seen F1 relative to round 1, averaged over 10 repetitions and then over the 34 tasks without images.
    }
    \label{fig:round_improve}
\end{figure}

As part of this RQ, we investigated improvement over rounds of meta-prompting. As shown in Fig.~\ref{fig:round_improve},  F1 in the seen data rose from round 1 to the final prompt function by 0.10 for both predictors with Gemini. It rose by 0.06 (model-call) and by 0.08 (agentic) with DeepSeek. All four rises were credible.

With $34$ tasks $\times$ $10$ repetitions, the agentic predictor ran code on the observations in 136/340 (Gemini) and 88/340 (DeepSeek) cases, mostly for short calculations that the model-call predictor can likely do while reasoning. The agentic predictor is also costly: with Gemini, meta-prompting with an agentic predictor took 33 minutes and 22.3 million tokens on average, against 19 minutes and 6.2 million with the model-call predictor, which is thus the more practical choice.

Additionally, considering the results for RQ1 and RQ2, we tried to understand what tended to make meta-prompting better across all 34 tasks with expert prompts. Using an LLM judge validated against two human annotators (details to be given in the appendix), we found that meta-prompting and expert prompts alike described the interaction scenario, the perception label and the features, but often differed in terms of stating prediction rules. The expert prompts gave rules in five of the eight datasets in Fig.~\ref{fig:expert_compare}, typically a short, general criterion. The prompts created via meta-prompting gave rules in all but one repetition per builder, about ten rules per prompt, each turning domain knowledge into a criterion for the task at hand, e.g., ``a robot waiting quietly while the user writes in a notebook is behaving appropriately rather than ignoring the user'' (SHREC Wellness Home: Engagement). These task-specific rules were a likely factor for the gains, as they naturally steer predictions.


Lastly, to test whether the builder relied on Internet content to achieve high performance, we removed its Asta literature tools, its web search and fetch tools, or both.
We ran these ablations on the task with the largest F1 gain over the expert prompt among the datasets that require an access request (SHREC Empathic: Conversational Mechanics) and among those that do not (Robot Errors in Data-driven HRI: Interaction Flow).
Each ablated condition used the model-call and the agentic predictor, with Gemini or DeepSeek, and 10 repetitions. As is shown in Table~\ref{tab:ablation_internet}, of the 24 ablated conditions, 22 were undecided against the original meta-prompting builds and had close F1.
The two exceptions were both on DeepSeek with agentic predictor: removing all Internet tools credibly lowered F1 on SHREC Empathic, while removing web search and fetch matched or outperformed the original on Robot Errors in Data-driven HRI.
Every ablated condition still credibly outperformed the expert prompt.
These ablations therefore suggest that the gain of meta-prompting over the expert prompts did not always depend on scholarly or web search.



\begin{table}[t]
\centering
\footnotesize
\setlength{\tabcolsep}{4pt}
\scalebox{0.9}{
\begin{tabular}{@{}lcccc@{}}
\toprule
 & \multicolumn{2}{c}{Gemini 3.8 Flash} & \multicolumn{2}{c}{DeepSeek V4.1 Flash} \\
\cmidrule(lr){2-3} \cmidrule(l){4-5}
 & Model-call & Agentic & Model-call & Agentic \\
\midrule
\multicolumn{5}{@{}l}{\textit{SHREC Empathic: Conversational Mechanics}} \\
Expert prompt & \multicolumn{2}{c}{0.31 $\pm$ 0.00} & \multicolumn{2}{c}{0.32 $\pm$ 0.00} \\
All tools & 0.80 $\pm$ 0.02 & 0.84 $\pm$ 0.02 & 0.68 $\pm$ 0.03 & 0.68 $\pm$ 0.04 \\
No Asta & 0.80 $\pm$ 0.02 & 0.81 $\pm$ 0.02 & 0.66 $\pm$ 0.03 & 0.66 $\pm$ 0.03 \\
No web & 0.77 $\pm$ 0.02 & 0.82 $\pm$ 0.02 & 0.68 $\pm$ 0.04 & 0.61 $\pm$ 0.05 \\
No Asta or web & 0.79 $\pm$ 0.02 & 0.81 $\pm$ 0.03 & 0.65 $\pm$ 0.04 & 0.55 $\pm$ 0.03 \\
\midrule
\multicolumn{5}{@{}l}{\textit{Robot Errors in Data-driven HRI: Interaction Flow}} \\
Expert prompt & \multicolumn{2}{c}{0.52 $\pm$ 0.00} & \multicolumn{2}{c}{0.56 $\pm$ 0.00} \\
All tools & 0.73 $\pm$ 0.01 & 0.74 $\pm$ 0.01 & 0.73 $\pm$ 0.01 & 0.71 $\pm$ 0.01 \\
No Asta & 0.72 $\pm$ 0.01 & 0.72 $\pm$ 0.01 & 0.72 $\pm$ 0.01 & 0.71 $\pm$ 0.01 \\
No web & 0.72 $\pm$ 0.01 & 0.72 $\pm$ 0.01 & 0.73 $\pm$ 0.01 & 0.72 $\pm$ 0.01 \\
No Asta or web & 0.73 $\pm$ 0.01 & 0.71 $\pm$ 0.01 & 0.73 $\pm$ 0.01 & 0.71 $\pm$ 0.01 \\
\bottomrule
\end{tabular}}
\caption{F1 on unseen data (mean $\pm$ std.\ err.\ over 10 repetitions) in the two tasks for ablation of Internet tools.}
\label{tab:ablation_internet}
\vspace{-1em}
\end{table}

\begin{table}[t]
\centering
\footnotesize
\setlength{\tabcolsep}{3pt}
\scalebox{0.9}{
\begin{tabular}{@{}lcccc@{}}
\toprule
 & \multicolumn{2}{c}{Gemini 3.8 Flash} & \multicolumn{2}{c}{Gemini 4 Argon} \\
\cmidrule(lr){2-3} \cmidrule(l){4-5}
 & Model-call & Agentic & Model-call & Agentic \\
\midrule
\multicolumn{5}{@{}l}{\textit{SHREC Wellness Home: Emotions}} \\
Expert prompt & \multicolumn{2}{c}{0.81 $\pm$ 0.00} & \multicolumn{2}{c}{0.80 $\pm$ 0.00} \\
Original builds & 0.68 $\pm$ 0.01 & 0.69 $\pm$ 0.01 & 0.65 $\pm$ 0.02 & 0.66 $\pm$ 0.03 \\
Up to 10 rounds & 0.71 $\pm$ 0.01 & 0.66 $\pm$ 0.01 & -- & -- \\
Balanced seen data & \textbf{0.75 $\pm$ 0.02} & \textbf{0.77 $\pm$ 0.01} & -- & -- \\
\midrule
\multicolumn{5}{@{}l}{\textit{SHREC Wellness Home: Social Context and Relationships}} \\
Expert prompt & \multicolumn{2}{c}{0.71 $\pm$ 0.01} & \multicolumn{2}{c}{0.71 $\pm$ 0.01} \\
Original builds & 0.64 $\pm$ 0.02 & 0.68 $\pm$ 0.01 & 0.64 $\pm$ 0.03 & 0.55 $\pm$ 0.02 \\
Up to 10 rounds & 0.60 $\pm$ 0.02 & 0.64 $\pm$ 0.01 & -- & -- \\
Balanced seen data & \textbf{0.67 $\pm$ 0.01} & \textbf{0.71 $\pm$ 0.01} & -- & -- \\
\midrule
\multicolumn{5}{@{}l}{\textit{SHREC Wellness Dorm: Social Context and Relationships}} \\
Expert prompt & \multicolumn{2}{c}{0.69 $\pm$ 0.01} & \multicolumn{2}{c}{0.79 $\pm$ 0.01} \\
Original builds & 0.64 $\pm$ 0.02 & 0.71 $\pm$ 0.03 & 0.76 $\pm$ 0.02 & 0.75 $\pm$ 0.02 \\
Up to 10 rounds & \textbf{0.68 $\pm$ 0.01} & 0.68 $\pm$ 0.01 & -- & -- \\
Balanced seen data & 0.65 $\pm$ 0.01 & \textbf{0.73 $\pm$ 0.01} & -- & -- \\
\midrule
\multicolumn{5}{@{}l}{\textit{SHREC Wellness Dorm: Emotions}} \\
Expert prompt & \multicolumn{2}{c}{0.75 $\pm$ 0.00} & \multicolumn{2}{c}{0.76 $\pm$ 0.01} \\
Original builds & 0.70 $\pm$ 0.01 & 0.75 $\pm$ 0.01 & 0.76 $\pm$ 0.01 & 0.74 $\pm$ 0.01 \\
Up to 10 rounds & \textbf{0.73 $\pm$ 0.01} & \textbf{0.76 $\pm$ 0.01} & -- & -- \\
Balanced seen data & 0.69 $\pm$ 0.01 & 0.73 $\pm$ 0.01 & -- & -- \\
\midrule
\multicolumn{5}{@{}l}{\textit{SHREC Empathic: Emotions}} \\
Expert prompt & \multicolumn{2}{c}{0.64 $\pm$ 0.00} & \multicolumn{2}{c}{0.63 $\pm$ 0.01} \\
Original builds & 0.60 $\pm$ 0.03 & 0.58 $\pm$ 0.03 & 0.48 $\pm$ 0.01 & 0.49 $\pm$ 0.01 \\
Up to 10 rounds & 0.56 $\pm$ 0.03 & 0.58 $\pm$ 0.01 & -- & -- \\
Balanced seen data & \textbf{0.63 $\pm$ 0.02} & \textbf{0.68 $\pm$ 0.02} & -- & -- \\
\bottomrule
\end{tabular}}
\caption{F1 on unseen data (mean $\pm$ std.\ err.\ over 10 repetitions) in the five tasks of RQ4. Bold marks the best Gemini 3.8 Flash setting per task and predictor.}
\vspace{-2em}
\label{tab:rq4}
\end{table}

\subsection{RQ3: Effect of Images on Meta-Prompting}
\label{sec:rq3}
On the 26 tasks that include video frames, with Gemini 3.8 Flash, adding images to the model-call predictor credibly improved F1 in 1 task, matched or outperformed builds without images in 4 more, and was undecided in 21. With the agentic predictor, images credibly improved F1 in 1 task, matched or outperformed builds without images in 4 more, were credibly worse in 1, and were undecided in 20. Averaged over tasks, images changed F1 by less than 0.01 for meta-prompting with both predictors. We suspect images of interactants helped little because relevant visual cues, such as a brief hesitation or a glance, are subtle and unfold over time~\cite{mathur2024advancing}, so a few still frames added little beyond the transcripts and logged features.

\subsection{RQ4: Improving the Most Challenging Tasks}
\label{sec:rq4}
We tested three changes to the build process on the five tasks in which meta-prompting with Gemini 3.8 Flash was credibly worse than the zero-shot expert prompt (Table~\ref{tab:rq4}).

\noindent\emph{-- More rounds.} Raising the limit from 3 to 10 rounds raised seen F1 on average from 0.81 to 0.90 (model-call) and from 0.82 to 0.91 (agentic), but changed unseen F1 credibly in no task. The gap between seen and unseen F1 widened in every task, on average from 0.15 to 0.25 and from 0.14 to 0.24.

\noindent\emph{-- Balanced seen data.} Scoring each round on all seen datapoints with the less common label and an equal number sampled from the rest raises F1 in 4 of the 5 tasks for each predictor, credibly in 1 with the model-call predictor and 2 with the agentic predictor. The prompts now correctly predict 0.54 (model-call) and 0.57 (agentic) of the unseen datapoints with the less common label, close to the 0.56 of the expert prompt. With the agentic predictor, they are no longer credibly below the expert prompt in any task and are credibly above it in one; with the model-call predictor they remain credibly below in 4. The remaining gap may come from smaller seen sets after balancing 
and from rules still fitted to few seen cases.

\noindent\emph{-- A stronger model.} Using Gemini 4 Argon as builder and predictor gives mixed results: F1 is credibly higher in 2 tasks and credibly lower in 1 with the model-call predictor, and credibly lower in 2 with the agentic predictor. Argon fits the seen data more closely (seen F1 of 0.97 or more in every task) but generalizes worse, with the gap between seen and unseen F1 more than doubling. Of the three changes, only balancing the seen data improved the prompts.

\section{Limitations \& Future Work}

Our experiments across a variety of interaction scenarios suggested that meta-prompting can oftentimes facilitate creating prompts for inferring human perceptions of robots with large models. 
To our knowledge, this is the first work to systematically investigate using an automatic prompt improvement method for predicting Theory-of-Mind constructs in HRI; nevertheless, the work is not without limitations. For example, it would be interesting to compare our meta-prompting approach with other optimization methods, e.g., which search more broadly for suitable solutions or use non-LLM approaches~\cite{deng2022rlprompt, guo2024connecting}. Future work could also explore using local LLMs, facilitating the use of the method in privacy-sensitive applications. Finally, we are interested in closing the loop: using the perception predictions to adapt robot behavior to users in the future.

\section*{Acknowledgments}

This work was partially supported by the U.S. National Science Foundation (Awards No. IIS-2143109 and OIA-2535195), the U.S. Air Force Office of Scientific Research (Award No. FA9550-24-1-0085), and Google. Any opinions, findings, and conclusions or recommendations expressed in this paper are those of the authors and do not necessarily reflect the views of the NSF, AFOSR, or Google.

\bibliographystyle{plainnat}
\bibliography{references}

@article{zhang2025predicting,
  title={Predicting human perceptions of robot performance during navigation tasks},
  author={Zhang, Qiping and Tsoi, Nathan and Nagib, Mofeed and Choi, Booyeon and Tan, Jie and Chiang, Hao-Tien Lewis and V{\'a}zquez, Marynel},
  journal={ACM Transactions on Human-Robot Interaction},
  volume={14},
  number={3},
  pages={1--27},
  year={2025},
  publisher={ACM, New York, NY}
}

@inproceedings{claure2025inferring,
  title={Inferring Human Fairness Judgments with Large Language Models in Human-Robot Interaction Scenarios},
  author={Claure, Houston and Moosa, Aly and V{\'a}zquez, Marynel},
  booktitle={2025 34th IEEE International Conference on Robot and Human Interactive Communication (RO-MAN)},
  pages={1159--1164},
  year={2025},
  organization={IEEE}
}

@inproceedings{wachowiak2024aligned,
  title     = {Are Large Language Models Aligned with People's Social Intuitions for Human--Robot Interactions?},
  author    = {Wachowiak, Lennart and Coles, Andrew and Celiktutan, Oya and Canal, Gerard},
  booktitle = {2024 IEEE/RSJ International Conference on Intelligent Robots and Systems (IROS)},
  pages     = {2520--2527},
  year      = {2024},
  doi       = {10.1109/IROS58592.2024.10801325}
}

@INPROCEEDINGS{shrec-LeeD-RSS-26,
    AUTHOR    = {Dong Won Lee AND Yubin Kim AND Sooyeon Jeong AND Denison Guvenoz AND Parker Malachowsky AND Louis-Philippe Morency AND Cynthia Breazeal AND Hae Won Park},
    TITLE     = {{Social Human Robot Embodied Conversation (SHREC) Dataset: Benchmarking Foundational Models' Social Reasoning}},
    BOOKTITLE = {Proceedings of Robotics: Science and Systems},
    YEAR      = {2026},
    ADDRESS   = {Sydney, Australia},
    MONTH     = {July},
    DOI       = {10.15607/RSS.2026.XXII.113}
}

@article{zhang2025few,
  title={Few-Shot Inference of Human Perceptions of Robot Performance in Social Navigation Scenarios},
  author={Zhang, Qiping and Tsoi, Nathan and Nagib, Mofeed and Chiang, Hao-Tien Lewis and V{\'a}zquez, Marynel},
  journal={arXiv preprint arXiv:2512.16019},
  year={2025}
}

@inproceedings{zhang2023llm_human_models,
  title     = {Large Language Models as Zero-Shot Human Models for Human-Robot Interaction},
  author    = {Zhang, Bowen and Soh, Harold},
  booktitle = {2023 IEEE/RSJ International Conference on Intelligent Robots and Systems (IROS)},
  pages     = {7961--7968},
  year      = {2023},
  doi       = {10.1109/IROS55552.2023.10341488}
}

@inproceedings{rueben2018privacy,
  title     = {Themes and Research Directions in Privacy-Sensitive Robotics},
  author    = {Rueben, Matthew and Aroyo, Alexander Mois and Lutz, Christoph and Schm{\"o}lz, Johannes and Van Cleynenbreugel, Pieter and Corti, Andrea and Agrawal, Siddharth and Smart, William D.},
  booktitle = {2018 IEEE Workshop on Advanced Robotics and its Social Impacts (ARSO)},
  pages     = {77--84},
  year      = {2018},
  doi       = {10.1109/ARSO.2018.8625758}
}

@inproceedings{bagdasarian2024airgapagent,
  title     = {{AirGapAgent}: Protecting Privacy-Conscious Conversational Agents},
  author    = {Bagdasarian, Eugene and Yi, Ren and Ghalebikesabi, Sahra and Kairouz, Peter and Gruteser, Marco and Oh, Sewoong and Balle, Borja and Ramage, Daniel},
  booktitle = {Proceedings of the 2024 on ACM SIGSAC Conference on Computer and Communications Security (CCS)},
  pages     = {3868--3882},
  year      = {2024},
  doi       = {10.1145/3658644.3690350}
}

@inproceedings{yang2024opro,
  title     = {Large Language Models as Optimizers},
  author    = {Yang, Chengrun and Wang, Xuezhi and Lu, Yifeng and Liu, Hanxiao and Le, Quoc V. and Zhou, Denny and Chen, Xinyun},
  booktitle = {International Conference on Learning Representations (ICLR)},
  year      = {2024}
}

@inproceedings{deng2022rlprompt,
  title     = {{RLPrompt}: Optimizing Discrete Text Prompts with Reinforcement Learning},
  author    = {Deng, Mingkai and Wang, Jianyu and Hsieh, Cheng-Ping and Wang, Yihan and Guo, Han and Shu, Tianmin and Song, Meng and Xing, Eric and Hu, Zhiting},
  booktitle = {Proceedings of the 2022 Conference on Empirical Methods in Natural Language Processing (EMNLP)},
  pages     = {3369--3391},
  year      = {2022},
  doi       = {10.18653/v1/2022.emnlp-main.222}
}

@article{dong2024pace,
  title     = {{PACE}: Improving Prompt with Actor-Critic Editing for Large Language Model},
  author    = {Dong, Yihong and Luo, Kangcheng and Jiang, Xue and Jin, Zhi and Li, Ge},
  journal   = {arXiv preprint arXiv:2308.10088},
  year      = {2024},
  url       = {https://arxiv.org/abs/2308.10088}
}

@inproceedings{zhou2018cost,
  title={Cost functions for robot motion style},
  author={Zhou, Allan and Dragan, Anca D},
  booktitle={2018 IEEE/RSJ International Conference on Intelligent Robots and Systems (IROS)},
  pages={3632--3639},
  year={2018},
  organization={IEEE}
}

@article{li2025survey,
  title={A survey of automatic prompt engineering: An optimization perspective},
  author={Li, Wenwu and Wang, Xiangfeng and Li, Wenhao and Jin, Bo},
  journal={arXiv preprint arXiv:2502.11560},
  year={2025}
}

@inproceedings{wang2024promptagent,
  title={Promptagent: Strategic planning with large language models enables expert-level prompt optimization},
  author={Wang, Xinyuan and Wang, Zhen and Li, Chenxi and Bai, Fan and Luo, Haotian and Zhang, Jiayou and Jojic, Nebojsa and Xing, Eric and Hu, Zhiting},
  booktitle={12th International Conference on Learning Representations, ICLR 2024},
  year={2024}
}

@inproceedings{lange2026shinkaevolve,
  title={Shinkaevolve: Towards open-ended and sample-efficient program evolution},
  author={Lange, Robert and Imajuku, Yuki and Cetin, Edoardo},
  booktitle={International Conference on Learning Representations},
  volume={2026},
  pages={74026--74078},
  year={2026}
}

@inbook{carlson2016metaperceptions,
  chapter={Metaperceptions: Do people know how others perceive them?},
  author={Carlson, Erika N and Barranti, Maxwell},
  year={2016},
  title={The social psychology of perceiving others accurately},
  publisher={CUP}
}

@inproceedings{bragg2026astabench,
  title={Astabench: Rigorous benchmarking of ai agents with a scientific research suite},
  author={Bragg, Jonathan and D'Arcy, Mike and Balepur, Nishant and Bareket, Dan and Dalvi Mishra, Bhavana and Feldman, Sergey and Haddad, Dany and Hwang, Jena and Jansen, Peter and Kishore, Varsha and others},
  booktitle={International conference on learning representations},
  volume={2026},
  pages={110136--110223},
  year={2026}
}

@article{Irfan_2026,
   title={Human-Robot Interaction Conversational User Enjoyment Scale (HRI CUES)},
   volume={17},
   ISSN={2371-9850},
   url={http://dx.doi.org/10.1109/TAFFC.2025.3590359},
   DOI={10.1109/taffc.2025.3590359},
   number={2},
   journal={IEEE Transactions on Affective Computing},
   publisher={Institute of Electrical and Electronics Engineers (IEEE)},
   author={Irfan, Bahar and Miniota, Jura and Thunberg, Sofia and Lagerstedt, Erik and Kuoppamäki, Sanna and Skantze, Gabriel and Pereira, André},
   year={2026},
   month=Apr, pages={1438–1453} }

@inproceedings{candon_pie,
author = {Candon, Kate and Zhang, Qiping and Lew, Alexander and Claure, Houston and Qian, Lena and Quarles, Alyssa and Sarkar, Chayan and V{\'a}zquez, Marynel},
title = {Learning Human Preferences over a Human-Robot Collaboration Based on Explicit and Implicit Human Feedback},
year = {2026},
doi = {10.1145/3757279.3785630},
booktitle = {Proceedings of the 21st ACM/IEEE International Conference on Human-Robot Interaction},
pages = {1040–1049},
numpages = {10},
location = {Edinburgh, Scotland, UK},
series = {HRI '26}
}

@inproceedings{candon_react,
author = {Candon, Kate and Georgiou, Nicholas C. and Zhou, Helen and Richardson, Sidney and Zhang, Qiping and Scassellati, Brian and V{\'a}zquez, Marynel},
title = {REACT: Two Datasets for Analyzing Both Human Reactions and Evaluative Feedback to Robots Over Time},
year = {2024},
doi = {10.1145/3610977.3637480},
booktitle = {Proceedings of the 2024 ACM/IEEE International Conference on Human-Robot Interaction},
pages = {885–889},
numpages = {5},
location = {Boulder, CO, USA},
series = {HRI '24}
}

@inproceedings{ravishankar_robot_errors,
author = {Ravishankar, Joshua and Doering, Malcolm and Kanda, Takayuki},
title = {Zero-Shot Learning to Enable Error Awareness in Data-Driven HRI},
year = {2024},
doi = {10.1145/3610977.3634940},
booktitle = {Proceedings of the 2024 ACM/IEEE International Conference on Human-Robot Interaction},
pages = {592–601},
numpages = {10},
location = {Boulder, CO, USA},
series = {HRI '24}
}

@inproceedings{jeong_wellness_dorm,
  author={Jeong, Sooyeon and Alghowinem, Sharifa and Aymerich-Franch, Laura and Arias, Kika and Lapedriza, Agata and Picard, Rosalind and Park, Hae Won and Breazeal, Cynthia},
  booktitle={2020 29th IEEE International Conference on Robot and Human Interactive Communication (RO-MAN)}, 
  title={A Robotic Positive Psychology Coach to Improve College Students’ Wellbeing}, 
  year={2020},
  volume={},
  number={},
  pages={187-194},
  doi={10.1109/RO-MAN47096.2020.9223588}}

@inproceedings{shen-etal-2024-empathicstories,
    title = "{E}mpathic{S}tories++: A Multimodal Dataset for Empathy Towards Personal Experiences",
    author = "Shen, Jocelyn and Kim, Yubin and Hulse, Mohit and Zulfikar, Wazeer and Alghowinem, Sharifa and Breazeal, Cynthia and Park, Hae",
    booktitle = "Findings of the Association for Computational Linguistics: ACL 2024",
    month = aug,
    year = "2024",
    address = "Bangkok, Thailand",
    publisher = "Association for Computational Linguistics",
    url = "https://aclanthology.org/2024.findings-acl.268/",
    doi = "10.18653/v1/2024.findings-acl.268",
    pages = "4525--4536"
}

@inproceedings{jeong_wellness_home,
author = {Jeong, Sooyeon and Aymerich-Franch, Laura and Alghowinem, Sharifa and Picard, Rosalind W. and Breazeal, Cynthia L. and Park, Hae Won},
title = {A Robotic Companion for Psychological Well-being: A Long-term Investigation of Companionship and Therapeutic Alliance},
year = {2023},
doi = {10.1145/3568162.3578625},
booktitle = {Proceedings of the 2023 ACM/IEEE International Conference on Human-Robot Interaction},
pages = {485–494},
numpages = {10},
location = {Stockholm, Sweden},
series = {HRI '23}
}

@article{corani2017statistical,
  title={Statistical comparison of classifiers through Bayesian hierarchical modelling},
  author={Corani, Giorgio and Benavoli, Alessio and Dem{\v{s}}ar, Janez and Mangili, Francesca and Zaffalon, Marco},
  journal={Machine Learning},
  volume={106},
  number={11},
  pages={1817--1837},
  year={2017},
  publisher={Springer}
}

@article{benavoli2017time,
  title={Time for a change: a tutorial for comparing multiple classifiers through Bayesian analysis},
  author={Benavoli, Alessio and Corani, Giorgio and Dem{\v{s}}ar, Janez and Zaffalon, Marco},
  journal={Journal of Machine Learning Research},
  volume={18},
  number={77},
  pages={1--36},
  year={2017}
}

@article{kruschke2018rejecting,
  title={Rejecting or accepting parameter values in Bayesian estimation},
  author={Kruschke, John K},
  journal={Advances in methods and practices in psychological science},
  volume={1},
  number={2},
  pages={270--280},
  year={2018},
  publisher={Sage Publications, Sage CA: Los Angeles, CA}
}

@inproceedings{zhang2023self,
  title={Self-annotation methods for aligning implicit and explicit human feedback in human-robot interaction},
  author={Zhang, Qiping and Narcomey, Austin and Candon, Kate and V{\'a}zquez, Marynel},
  booktitle={Proceedings of the 2023 ACM/IEEE International Conference on Human-Robot Interaction},
  pages={398--407},
  year={2023}
}

@inproceedings{mathur2024advancing,
  title={Advancing social intelligence in ai agents: Technical challenges and open questions},
  author={Mathur, Leena and Liang, Paul Pu and Morency, Louis-Philippe},
  booktitle={Proceedings of the 2024 Conference on Empirical Methods in Natural Language Processing},
  pages={20541--20560},
  year={2024}
}

@inproceedings{guo2024connecting,
  title={Connecting large language models with evolutionary algorithms yields powerful prompt optimizers},
  author={Guo, Qingyan and Wang, Rui and Guo, Junliang and Li, Bei and Song, Kaitao and Tan, Xu and Liu, Guoqing and Bian, Jiang and Yang, Yujiu},
  booktitle={International Conference on Learning Representations},
  volume={2024},
  pages={34133--34156},
  year={2024}
}

\end{document}